\documentclass[pmlr,twocolumn,10pt]{jmlr}

\mlhtrack{findings}

\newif\iffinal
\finaltrue  

\iffinal
    \ifmlhneedspmlr
      \jmlrvolume{XXX}
      \jmlryear{2026}
    \fi
    \ifmlhfindings \jmlrproceedings{}{ML4H 2026 - Findings Track}\fi
    \ifmlhdemo     \jmlrproceedings{}{ML4H 2026 - Demo Track}\fi
    \jmlrworkshop{Machine Learning for Health (ML4H) 2026}
\else
    \jmlrproceedings{}{Submitted to ML4H 2026: \mlhtrackname}
    \jmlrworkshop{Machine Learning for Health (ML4H) 2026}
\fi

\usepackage{booktabs}
\usepackage{siunitx}
\newcommand{\AUPRCc}{AUPRC$_{c}$}
\newcommand{\AUPRCl}{AUPRC$_{l}$}

\usepackage{seqsplit}
\usepackage{float}
\usepackage{array}

\newcommand{\equal}[1]{{\hypersetup{linkcolor=black}\thanks{#1}}}

\theorembodyfont{\upshape}
\theoremheaderfont{\scshape}
\theorempostheader{:}
\theoremsep{\newline}

\title[Grad-CAM Seed Sensitivity]{Seed Sensitivity of Grad-CAM Localization Rankings in Chest X-ray Pneumonia Detection}

\author{%
 \Name{Elaine Wynette Wijaya}\equal{These authors contributed equally and share first\newline authorship.} \Email{elainewijaya97@gmail.com}\\
 \addr Sekolah Pelita Harapan Lippo Village, Indonesia
 \AND
 \Name{Nathan Peter}\footnotemark[1] \Email{nathanxpeter@gmail.com}\\
 \addr University of Texas at Dallas, United States of America
 \AND
 \Name{Ryan Varghese}\footnotemark[1] \Email{ryan.varghese2027@gmail.com}\\
 \addr North Garland High School, United States of America
 \AND
\Name{Elizabeth Anne Krupinski}\equal{Senior Author} \Email{ekrupin@emory.edu}\\
 \addr Emory University, United States of America
}

\begin{document}
\raggedbottom
\maketitle\begin{abstract}
Saliency benchmarks rank methods such as Grad-CAM against radiologist annotations using a single training run per method, and check repeatability by map similarity rather than by the stability of the localization score. We retrain one fixed DenseNet-121 pneumonia classifier on the RSNA dataset 21 times, changing only the random seed, and score Grad-CAM against ground-truth boxes on 601 test patients by the per-image area under the precision-recall curve (AUPRC). Classification is stable across seeds (ROC-AUC $0.858 \pm 0.003$); localization is not (per-seed mean AUPRC 0.267--0.351, standard deviation (SD) 0.024). Within this one pipeline, 52\% of the 210 seed pairs differ in mean AUPRC by more than 0.02, and seed choice alone decides whether Grad-CAM beats an image-independent center-Gaussian prior (0.281): 11 seeds score above it and 10 below. Neither Grad-CAM nor vanilla gradient beats an average-box baseline (0.450) on any seed. The spread persists when Grad-CAM is taken from a finer $14\times14$ layer (SD 0.020) or upsampled by nearest neighbor (SD 0.019). In a pre-registered second measurement, vanilla gradient varies a third as much as Grad-CAM (SD 0.008) and scores higher on all 21 seeds, the opposite of a published order; because the order never changes across seeds, this is a difference between pipelines and not a seed effect. Against that published ranking, which comes from a different pipeline, at most one adjacent gap (0.02) is within a spread we measured, so we do not claim the ranking is unstable. The scope is a single dataset, model architecture, training configuration, and task. We recommend reporting the seed SD with a bootstrap interval over at least 10 seeds, together with an image-independent baseline scored on the same protocol.
\end{abstract}

\begin{keywords}
Grad-CAM, saliency maps, reproducibility, medical imaging, explainable AI (XAI), pre-registration
\end{keywords}

\paragraph*{Data and Code Availability}
This study uses the RSNA Pneumonia Detection Challenge Kaggle Dataset \citep{stein2018, shih2019}. All of our code is present on GitHub along with our frozen configurations and 21 seeds, pre-registration with amendment logs, rehearsal SHA-256 hashes, and the scoring and analysis. Our trained checkpoints, however, are not redistributed. The training kit reproduces them from the seeds listed, notebooks, and frozen configurations. 
All of our runs for the experiment were done on a single NVIDIA A100 GPU with configurations finalized and confirmed before experimentation. GitHub Code Repository with configuration and other material needed to reproduce this experiment: \url{https://github.com/The-IT-Official/ml4h-paper-331}.

\paragraph*{Institutional Review Board (IRB)}
This study used exclusively publicly available, de-identified data and involved no human participants; IRB approval was not required.

\section{Introduction}

Saliency maps are the primary tool used to make convolutional classifiers used
in medical imaging inspectable: given a chest radiograph and a model's
prediction, Grad-CAM and related methods produce a coarse heatmap intended to
show which regions of the image drove that prediction. When ground-truth
annotations exist, benchmark studies score these heatmaps against radiologist
bounding boxes and rank saliency methods against one another, and these
rankings can shape which method a downstream tool or paper adopts as its
default explanation.

Existing benchmarks of this kind, including the reference ranking of
\citet{arun} that we compare against, are built from a single trained model
per method. Repeatability is checked by training a second model from a
different initialization and measuring how similar the resulting maps are to
the first, typically with structural similarity (SSIM). A saliency method that
produces visually similar maps across two initializations is then classified
as repeatable, and its single-run score is entered into the ranking table as
if it were representative of the method rather than of that one training run.

This leaves a gap between what is measured and what is assumed. Map similarity
and localization-score stability are different quantities: two Grad-CAM maps
can agree closely enough to score well on SSIM while still producing area under the precision-recall
curve (AUPRC) values against ground-truth boxes that differ materially from one training run to the next. Outside medical imaging, seed choice alone is
already known to move both predictions \citep{picard2021} and the explanations
built on top of them \citep{madhyastha2019} by non-trivial margins, and
\citet{bouthillier2021} argue that no single-run comparison can be treated as
reliable until every source of randomness in the pipeline has been varied.
\citet{damour2022} give this instability a name, underspecification, and note
that models fitting the same data equally well can still differ on behaviors
the evaluation was never designed to catch. None of this literature, however,
reports the seed-induced variability of a ground-truth-anchored localization
score for a single fixed architecture, which is the quantity a benchmark
ranking actually depends on.

We measure that quantity. We retrain one fixed DenseNet-121 pneumonia classifier on the RSNA Pneumonia Detection Challenge dataset \citep{stein2018} 21 times, changing only the random seed, and score Grad-CAM for every run against radiologist boxes on the same 601 test patients. Two hypotheses were pre-registered against the eight-method ranking of \citet{arun}: that the seed-induced spread of Grad-CAM's localization score, defined as the SD of per-seed mean AUPRC, is comparable to or exceeds at least one adjacent gap in that ranking (H1), and that substituting each seed's score into the ranking produces at least two adjacent-pair inversions in at least three of the 21 seeds (H2). As a second pre-registered measurement, we score vanilla gradient saliency \citep{simonyan2014} on the identical checkpoints.

The main results are comparisons made entirely inside this pipeline. Classification is stable across seeds while Grad-CAM localization is not. Two training runs that differ only in seed differ in mean AUPRC by more than 0.02 in about half of all seed pairs, and seed choice alone decides whether Grad-CAM scores above or below an image-independent center prior. The spread persists when Grad-CAM is taken from a finer $14\times14$ layer, and it is method-dependent: vanilla gradient varies a third as much. The comparison with the published ranking is weaker than the within-pipeline evidence, because that ranking comes from a different architecture, map resolution, and data subset; we use it only to illustrate scale (Sections~\ref{sec:res_gaps} and~\ref{sec:disc_pipeline}). For benchmark practice, the implication is that a localization score from one training run should be reported with its seed spread and with an image-independent baseline scored on the same protocol.

\section{Related Work}

\subsection{Saliency Map Trustworthiness}

\citet{arun} evaluated eight saliency methods, including Grad-CAM, on the
same RSNA dataset that is used here, scoring localization utility by
AUPRC and assessing repeatability by training two separately initialized
models and comparing the resulting maps with structural similarity (SSIM),
reporting $0.68 \pm 0.16$ for Grad-CAM and classifying it as repeatable on that
basis; their published ranking is the reference table we test against. They also report an average bounding-box baseline, constructed from the mean of all ground-truth boxes and therefore using no information from the individual image, which scored 0.465 against Grad-CAM's 0.41 on this dataset.
\citet{saporta2022} extended this line of work to CheXpert, which excludes pneumonia as a clinical rather than radiological diagnosis, and found
that even the best-performing method fell well short of human-level
localization. \citet{venkatesh2024} applied the same four-criterion framework
introduced by Arun et al. (localization utility, weight-randomization
sensitivity, repeatability, and reproducibility) to musculoskeletal X-rays,
evaluating six gradient-based methods on the MURA dataset, and again found
that none of them met the trustworthiness bar set by the localization
networks used as a comparator.  

Across this body of work, repeatability and reproducibility are assessed by
comparing maps to one another, typically with a similarity metric such as
SSIM, rather than by measuring the stability of the localization score a map
produces. A method can therefore be classified as repeatable under a
map-similarity criterion while the AUPRC or hit-rate scores derived from
those maps still vary from one training run to the next. We
measure the latter quantity directly, across 21 seeds of one fixed
architecture, which is the gap this paper addresses.

The closest prior checks differ from ours in what they vary and what they measure. \citet{arun} compare maps from two separately trained models by SSIM, which is map similarity and not variance of the localization score. \citet{zhang2024} test how saliency maps respond to adversarial perturbation and report no variance across training runs. \citet{saporta2022} ensemble checkpoints and bootstrap over test images only. None reports the seed variance of a localization score. Our measurement adds three points. Stable accuracy does not imply stable explanations: the ROC-AUC SD is 0.003 while the localization SD is 0.024. For Grad-CAM in this setting, the seed alone decides whether the method beats an image-independent baseline. And the variability is method-dependent, so a single allowance for seed noise is not enough.

\subsection{Seed and Randomness Sensitivity}

Seed choice alone can produce meaningful swings in reported accuracy:
\citet{picard2021} show that changing only the random seed shifts CIFAR and
ImageNet accuracy by non-trivial margins, which is a measurement of accuracy, not of explanations. Separately, and as our own observation rather than theirs, the chest-imaging saliency evaluations we surveyed each report localization from one training configuration, with no variance across seeds (Appendix~\ref{apd:survey}). \citet{madhyastha2019} extend this concern from
predictions to explanations, finding that attention-based interpretability
scores in NLP models vary substantially across seeds; to our knowledge no
equivalent measurement exists for vision or medical imaging.
\citet{bouthillier2021} argue more broadly that every source of randomness in
a training pipeline, not the seed in isolation, must be varied before a
single-run comparison can be treated as reliable. \citet{damour2022}
formalize this instability as underspecification: many models can fit the
same training data equally well while differing on behaviors the evaluation
protocol never measures, which is one way of stating our own result: that
models with near-identical validation AUC produce different localization
maps. Taken together, this literature establishes that seed-induced variability
is a known risk for both predictions and their explanations, but each prior
study measures variability in accuracy or in prediction-level explanations.
None report variability in a ground-truth-anchored localization score across
many seeds of a single fixed architecture, which is what we measure here.
\section{Methodology}
\subsection{Dataset and Data Splits}
This study uses the RSNA Pneumonia Detection Challenge dataset \citep{stein2018}, a publicly released collection of frontal chest radiographs annotated with bounding boxes marking regions of lung opacity. We use the binary Target label supplied with the dataset, where 1 denotes lung opacity, and 0 covers both normal images and those labeled No Lung Opacity/Not Normal. The 26,684 images were partitioned into fixed 70/20/10 train, validation, and test splits of 18,678, 5,340, and 2,666 images. Splits were made at the patient level, so all images from a given patient fall in a single split. The same splits were kept unchanged across all 21 confirmatory seeds. The test split contains 601 positive images with bounding boxes, which serve as the localization ground truth; localization is scored on those images only.

\subsection{Model and Training}
We used the DenseNet-121 model \citep{huang2017}, initialized with torchxrayvision's \citep{cohen2022} \texttt{densenet121-res224-mimic\_nb} weights, and trained end-to-end as a binary
classifier on image-level labels. Bounding boxes were not used in training; they
served only as the localization ground truth at scoring time.

Our model uses MIMIC-NB pretrained weights, trained on grayscale chest radiographs as input and therefore accepting a single input channel without needing conversion \citep{cohen2022}.

Each run saved two checkpoints: the epoch with the largest validation area under the receiver operating characteristic curve (ROC-AUC) and the final epoch. The pre-registration specifies the final epoch for all confirmatory analysis; the best-validation checkpoint is used only for the exploratory comparison in \ref{sec:res_checkpoint_independence}.
\begin{table}[htbp]
\centering
\small
\caption{Data augmentation applied during training \citep{buslaev2020}}
\label{tab:augmentations}

\begin{tabular}{@{}llc@{}}
\toprule
\textbf{Augmentation} & \textbf{Parameters} & \textbf{Prob} \\
\midrule
Rotate & limit $7^{\circ}$ & 0.5 \\
Shift-scale-rotate & shift 0.05, scale 0.05 & 0.5 \\
Brightness/contrast & 0.10 / 0.10 & 0.5 \\
Resize & $224 \times 224$ & 1.0 \\
\bottomrule
\end{tabular}
\end{table}

\begin{table}[htbp]
\centering
\small
\caption{Optuna-Selected Training Hyperparameters}
\label{tab:hyperparams}
\begin{tabular}{@{}l>{\raggedright\arraybackslash}p{0.55\columnwidth}@{}}
\toprule
\textbf{Hyperparameter} & \textbf{Value} \\
\midrule
Learning rate & $4.449 \times 10^{-4}$ \\
Weight decay & $1.356 \times 10^{-5}$ \\
Dropout & 0.337 \\
Batch size & 128 \\
Optimizer & AdamW \\
LR schedule & Cosine, $T_{\max}=25$ \\
Epochs & 25 \\
Backbone & Fully trained \\
Loss & Class-weighted two-class cross-entropy \\
\bottomrule
\end{tabular}
\end{table}

Hyperparameters were selected using Optuna \citep{akiba2019} with pruning rather than manual
tuning. Optuna ran 25 trials using search seed 42, completed before any
confirmatory run. The best trial reached a validation ROC-AUC of 0.8684, with
the optimum flat within $\pm0.02$. 

All 21 seeds used for the saliency experiments were fixed in advance and listed
in the pre-registration (Section~\ref{sec:design}).

\subsection{Determinism}
PyTorch deterministic algorithms were enabled throughout \citep{paszke2019}, so the same seed gives identical weights and differences between runs come from the seed alone. All training ran on a single NVIDIA A100 GPU. The settings, the rehearsal check, and the output hashes are in Appendix~\ref{apd:repro}.

\subsection{Grad-CAM and Export}
Grad-CAM \citep{selvaraju2017} is the object of study in this paper: the analysis measures whether its
localization scores are stable across seeds. Grad-CAM (Gradient Weighted Class Activation Mapping) is a post-hoc visualization method for convolutional networks. \\

Let $A^k \in \mathbb{R}^{u \times v}$ be the $k$-th channel of the final
convolutional feature map, where $u$ and $v$ are its height and width, $i$ and
$j$ index its spatial positions, and $Z = uv$ is the number of positions. The
channel importance weight $\alpha_k^c$ for class $c$ and channel $k$ is the
global average pool of the gradient of the class logit $y^c$ with respect to
$A^k$:
\begin{equation}
\alpha_k^c = \frac{1}{Z}\sum_i \sum_j \frac{\partial y^c}{\partial A_{ij}^k}
\label{eq:alpha}
\end{equation}
The Grad-CAM localization map is the ReLU-rectified weighted sum of feature
maps over channels:
\begin{equation}
L_{\mathrm{Grad\text{-}CAM}}^c = \mathrm{ReLU}\left(\sum_k \alpha_k^c A^k\right)
\label{eq:2}
\end{equation}

Grad-CAM was computed at the
post-ReLU final DenseNet feature block, with the pneumonia logit backpropagated
and gradients global-average-pooled into per-channel weights. The implementation
took the mean over channels rather than the sum, which is equal to Eq.~2 up to a
positive constant and is rank-invariant. Signed $7\times7$ maps were saved per
(seed, image) pair. The $7 \times 7$ resolution follows directly from the architecture: DenseNet-121 downsamples the $224 \times 224$ input by a total stride of 32, giving a final feature map of $224 / 32 = 7$ spatial units per side.

\subsection{Design and Pre-Registration}\label{sec:design}
The study varies the random seed alone across 21 confirmatory seeds of a frozen
configuration on a single machine, scoring a fixed epoch for every seed in all confirmatory analysis, with no seed exclusion and a bit-identity rehearsal gate before any confirmatory run. The analysis plan specifies the spread statistic (the standard deviation (SD) of per-seed mean AUPRC, a bootstrap 95\% confidence interval over 1{,}000 resamples of seeds, comparison against each adjacent gap in the reference ranking, the flip matrix, per-image variability as median and IQR, and a model-equivalence control over test AUC). Two hypotheses were registered. H1: the seed-induced spread of Grad-CAM's
localization score is comparable to or exceeds at least one adjacent gap in the
published eight-method ranking \citet{arun}. H2: Substituting each
seed's mean score into that ranking produces at least two adjacent-pair
inversions in at least three of the 21 seeds. The pre-registration and its amendments log are given in the appendix.

\subsection{Scoring Protocol}\label{sec:scoring}
We score classification and localization by the area under the precision-recall curve. We write \AUPRCc{} for the image-level classification metric, where each image contributes one prediction, and \AUPRCl{} for the per-image localization metric, where each pixel of the map is a prediction and pixels inside a ground-truth box are positives. AUPRC without a subscript always means \AUPRCl{}.

We rectified each raw $7\times7$ Grad-CAM map at scoring time, setting negative values to zero, following Grad-CAM Equation 2 and consistent with \citet{arun}. The rectified map was max-normalized per image to $[0,1]$, with the maximum clamped at a floor of $10^{-8}$, and upsampled bilinearly from $7\times7$ to $1024\times1024$ at scoring time. No threshold was applied at any stage: the continuous normalized map was scored directly.

The primary score is the per-image AUPRC of the continuous normalized map against a binary mask formed from the union of all ground-truth bounding boxes for that patient, implemented as \texttt{sklearn.metrics.average\_precision\_score} \citep{pedregosa2011}. Each pixel of the map is treated as a continuous output from a binary classifier, with pixels inside a box as positives. The pre-registered secondary score is the pointing-game hit rate: the fraction of images whose maximum-intensity map location falls inside any ground-truth box. Three image-independent baselines are scored under the same protocol: a random ranking of pixels, whose expected score is the positive-pixel rate (0.117); a center prior, a fixed isotropic Gaussian centered on the image with $\sigma = 204.8$ pixels (one fifth of the image width) on the $1024\times1024$ grid; and an average-box prior, the mean of the box masks of the 5{,}411 positive RSNA patients outside the test set. The average-box baseline was added after review. Negative test images were excluded. Each of the 601 box-bearing test images comes from a distinct patient, so images and patients coincide in every localization analysis.

\enlargethispage{\baselineskip}
\subsection{Second Saliency Method}
As a pre-registered secondary measurement, vanilla gradient saliency \citep{simonyan2014} was
computed on the same 21 epoch-25 checkpoints and the same test images, scored
under the identical protocol as Grad-CAM. The map is the absolute value of the
gradient of the pneumonia logit with respect to the $1\times224\times224$ input, the same logit used for Grad-CAM, with no smoothing. The measurement was registered before any gradient map was
computed, and the export was checked for determinism (Appendix~\ref{apd:repro}).

\section{Results}

\subsection{Reproducibility Across Seeds} \label{sec:res_reproducibility}
Test ROC-AUC was $0.858 \pm 0.003$ (mean $\pm$ SD; range 0.853--0.866) and \AUPRCc{} was $0.650 \pm 0.010$. Classification and localization have different chance floors, so we express each spread as a fraction of the headroom between the mean score and its floor: 0.500 for ROC-AUC and the positive-pixel rate, 0.117, for localization AUPRC. The ROC-AUC spread is 0.8\% of its headroom ($0.003/0.358$). The Grad-CAM localization spread reported in Section~\ref{sec:res_gaps} is 14\% of its headroom ($0.0243/0.173$). The SD is the pre-registered spread statistic; because these scores are bounded, we also report quantiles of the 21 per-seed values as median (interquartile range): ROC-AUC 0.858 (0.856--0.860), \AUPRCc{} 0.651 (0.644--0.656), Grad-CAM AUPRC 0.283 (0.270--0.302), Grad-CAM pointing-game hit rate 0.356 (0.334--0.391), vanilla-gradient AUPRC 0.373 (0.363--0.376), and vanilla-gradient pointing-game hit rate 0.609 (0.589--0.614).

\subsection{Seed Variability Within One Pipeline}\label{sec:res_gaps}
Across the 21 seeds, the mean per-image AUPRC of the epoch-25 Grad-CAM maps ranged
from 0.267 to 0.351 (mean 0.290). The pre-registered spread statistic, the
SD of per-seed means, was 0.0243 (bootstrap 95\% CI 0.0144--0.0309).

The clearest evidence of what this spread means uses only quantities produced by the same backbone, data, and scorer. Among the 210 pairs of seeds, 52\% differ in mean AUPRC by more than 0.02 and 73\% by more than 0.01; the largest difference is 0.084. Two training runs of the same method that differ only in seed therefore usually differ by more than 0.01 AUPRC. Section~\ref{sec:res_gaussian} shows that the same spread decides whether Grad-CAM scores above or below an image-independent prior. These pairwise figures were computed after review and are exploratory.

\paragraph{Comparison with a published ranking (H1).}
H1 compared the spread with the adjacent gaps in the eight-method ranking of \citet{arun} (Appendix~\ref{apd:comparator}; Figure~\ref{fig:gaps}). That ranking comes from a different pipeline: InceptionV3 rather than DenseNet-121, $10\times10$ rather than $7\times7$ Grad-CAM maps, and a curated 14{,}863-image subset rather than all 26{,}684 images. Our spread and their gaps are therefore not directly comparable, and we use the gaps only as an illustration of scale.

As registered, H1 is met: the two smallest nonzero gaps (0.02 and 0.01) are at or below 0.0243. Because the registered falsification rule required the spread to be small relative to every gap, H1 could not have failed, since no spread falls below a gap of 0.00; like H2, the criterion was weaker than we intended. We do not treat this as evidence that the published ranking is unstable, for three reasons. First, two further gaps are reported as 0.00, and any nonzero spread exceeds a tie, so they are not evidence. Second, the 0.01 gap separates two methods whose spread we did not measure, and vanilla gradient shows that spread is method-dependent (Section~\ref{sec:res_vanilla}). Third, restricting the comparison to gaps next to a method we measured leaves the two gaps bounding Grad-CAM (0.07 below and 0.11 above, or 2.9 and 4.5 seed SDs) and the 0.02 gap below vanilla gradient; the last is within Grad-CAM's spread but well above vanilla gradient's own (0.008). At most one published gap is therefore in range, and arguably none.

\begin{figure}[htbp]
\floatconts
  {fig:gaps}
  {\caption{Seed spread with 95\% CI against the seven adjacent gaps in the published ranking. Dark bars are the three gaps adjacent to a method whose spread we measured; grey bars are ties or gaps between methods we did not measure.}}
  {\includegraphics[width=\linewidth]{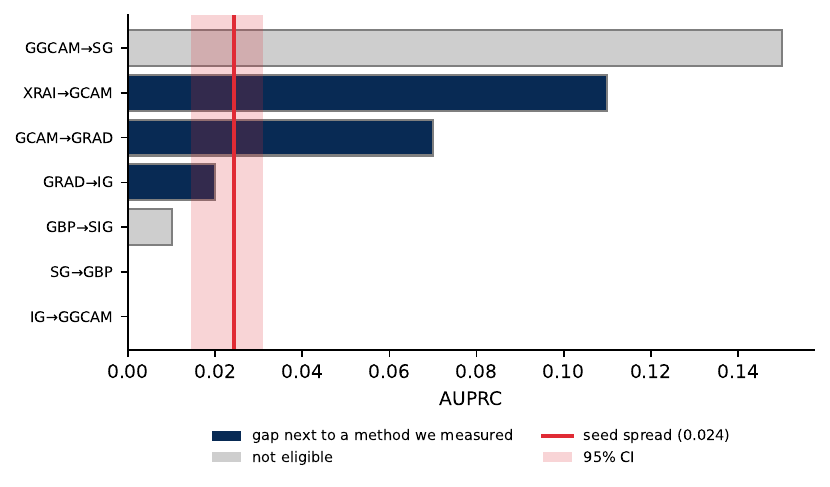}}
\end{figure}
\subsection{Ranking Flips as Pre-Registered} \label{sec:res_flips}
H2 is reported as registered and is not supported. Substituting each seed's mean Grad-CAM score into the published table produced one adjacent flip in 20 of 21 seeds and none in the remaining seed, so the criterion of at least two flips in at least three seeds was not met.

The criterion was unreachable by construction. An adjacent-pair inversion can occur only in a pair that contains the substituted method, because a pair of two unchanged methods cannot invert. Grad-CAM belongs to two adjacent pairs, one with the method above it and one with the method below, and a single score cannot rise above its upper neighbor and fall below its lower neighbor at once. No more than one inversion per seed was possible under any outcome. This was identified and recorded in the amendments log before the flip matrix was inspected.

The single observed flip is a level offset, not seed variability: our mean of 0.290 is below the published 0.41, so 20 of 21 seeds fall below the next-ranked method (0.34) whatever their spread. The post-hoc analysis in Appendix~\ref{apd:h2posthoc} removes the offset by centering each seed's deviation on the published value, and leaves zero flips.

\subsection{Image-Independent Baselines} \label{sec:res_gaussian}
The analyses in this section were not pre-registered and are exploratory. Three image-independent baselines were scored under the same protocol as the saliency maps (Section~\ref{sec:scoring}).

\paragraph{Random baseline.} All 21 seeds exceeded the positive-pixel rate of 0.117; the lowest seed was 0.267 (Figure~\ref{fig:perseed}). None of the 12{,}621 seed-image maps was all zero.

\paragraph{Center prior.} The center prior scores 0.281 against a 21-seed Grad-CAM mean of 0.290, a margin of 0.009. Eleven seeds scored above the prior and ten below. In paired Wilcoxon tests across images, all ten seeds below the prior were significantly below it (largest $p = 0.035$), and five of the eleven seeds above it were significantly above it (the two $p$ values nearest $\alpha = 0.05$ were 0.0497 and 0.0558). The seed spread (0.024) is 2.7 times the margin, so whether a single run of Grad-CAM beats an image-independent prior depends on the seed.

\paragraph{Average-box prior.} The average-box prior scores 0.450, close to the 0.465 that \citet{arun} report for their own average-box baseline. Neither saliency method beats it on any seed: the highest Grad-CAM seed is 0.351 and the highest vanilla-gradient seed is 0.378 (Section~\ref{sec:res_vanilla}). The same holds in \citet{arun}, where Grad-CAM (0.41) and vanilla gradient (0.34) both fall below the average box. In both setups, the seed spread and the order of these two methods describe differences among maps that do not outperform a prior built only from where boxes usually lie.

\begin{figure*}[t]
\floatconts
  {fig:perseed}
  {\caption{Per-seed mean Grad-CAM AUPRC for the 21 seeds, ordered by score. Red bars are seeds below the center-Gaussian prior (0.281); blue bars are seeds above it. Dotted line: random baseline (0.117). Dash-dotted line: the Grad-CAM value published by \citet{arun} (0.41), from a different pipeline.}}
  {\includegraphics[width=0.8\textwidth]{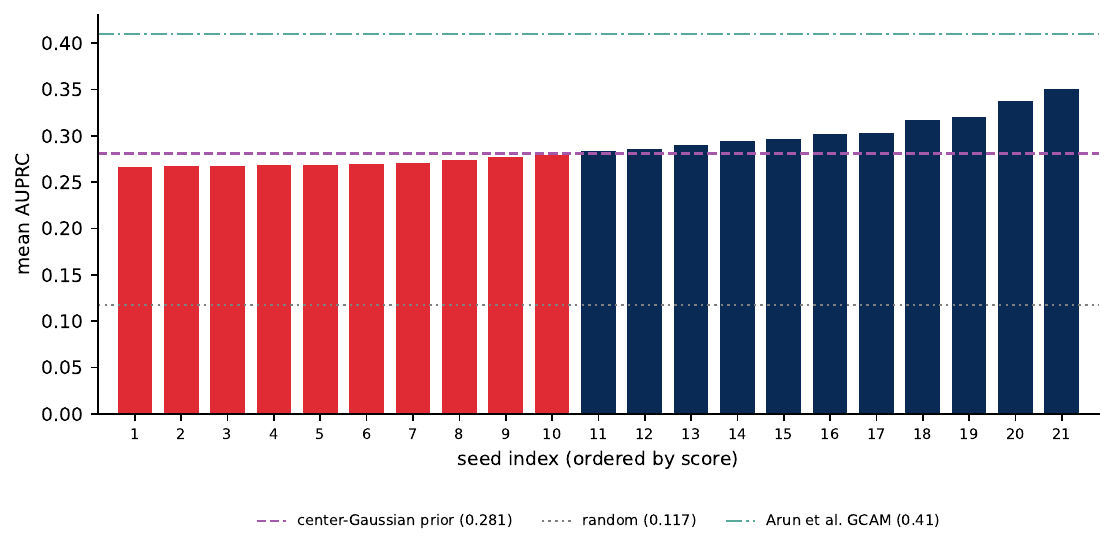}}
\end{figure*}

\subsection{Localization–Classification Independence} \label{sec:localization-class}
The correlation analysis was not pre-registered, marking the finding as
exploratory. The per-seed mean AUPRC vs test ROC-AUC returned a Pearson
correlation of $-0.028$ ($ p$-value $= 0.90$, bootstrap 95\% confidence interval of
$[-0.38, 0.42]$, and a Spearman rank correlation of 0.05). The per-seed mean
AUPRC vs test \AUPRCc{} returned a Pearson correlation of $-0.033$ ($ p$-value
$= 0.89$, bootstrap 95\% confidence interval of $[-0.41, 0.46]$, and a Spearman rank
correlation of $-0.11$). With 21 seeds, the confidence interval excludes only
$|r|$ above roughly 0.4, so the data rule out a strong association, not a weak
one (Figure~\ref{fig:locclass}). The seed with the highest test ROC-AUC (seed
256, with a ROC-AUC score of 0.866) ranks 12th out of 21 seeds on localization
(with an AUPRC score of 0.279).

\begin{figure*}[t]
\floatconts
  {fig:locclass}
  {\caption{Per-seed localization AUPRC against test ROC-AUC (left; $r=-0.03$, $p=0.90$) and test \AUPRCc{} (right; $r=-0.03$, $p=0.89$). Dashed line: center-Gaussian prior (0.281). Neither panel shows a trend.}}
  {\includegraphics[width=0.8\textwidth,keepaspectratio]
   {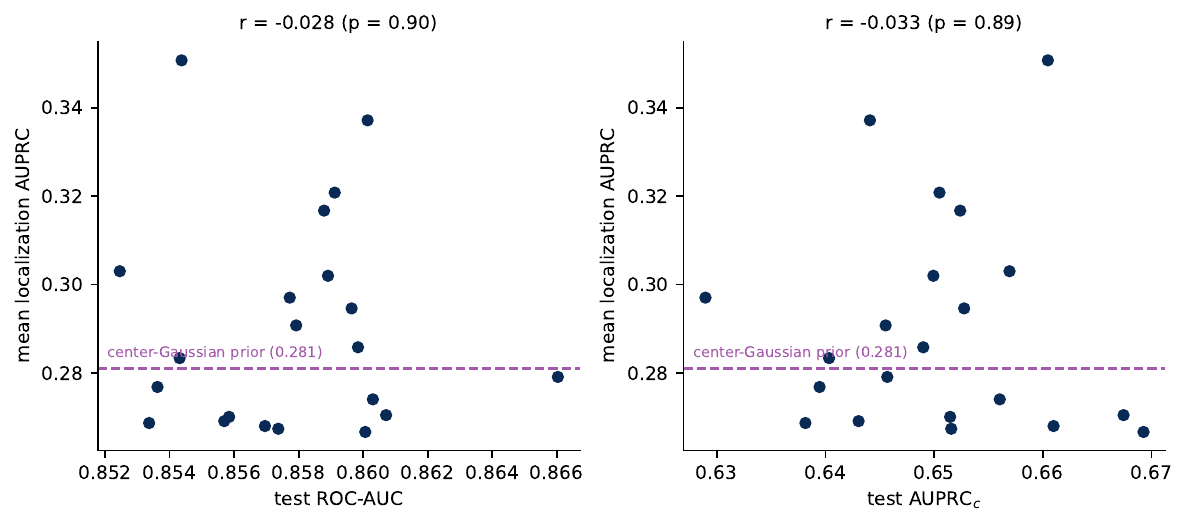}}
\end{figure*}
\subsection{Per-Image and Per-Patient Instability} \label{sec:res_image/patient}
The per-image SD of AUPRC across the 21 seeds had a median
of 0.097 (bootstrap 95\% confidence interval of 0.090--0.102) and an
interquartile range of 0.053--0.145 (Figure~\ref{fig:imagesd}). This is
roughly four times the per-seed spread (0.024). The ratio is a mechanical
consequence of averaging and not a separate finding: each per-seed mean
averages over 601 images before the between-seed SD is taken, which cancels
most per-image variation. Because each image comes from a distinct patient,
per-image and per-patient variability are the same quantity here.

The following analyses are exploratory, as they were not marked in the
pre-registration. 85.7\% of images vary across seeds by more than 0.02, and
41.4\% by more than 0.11, the larger of the two gaps bounding Grad-CAM
(XRAI $\rightarrow$ GCAM), not the widest gap in the table (0.15). Map agreement, defined as the mean pairwise Spearman correlations
between two seeds' $7 \times 7$ maps, was $0.63 \pm 0.25$, with the
SD taken across the 126{,}210 image-pair comparisons
(601 images $\times$ 210 seed pairs). Peak-activation distance was measured between peak locations on the $7 \times 7$ maps, then converted to pixel units by multiplying by 146.3
($1024/7$, the width of one cell). The mean distance was 273 pixels with an
SD of 265. The granularity is one cell: the same cell gives 0,
while adjacent cells give 146.3. All 21 models agree on the binary label for 59.4\% of test
images (and disagree on 40.6\%). Pointing-game hit rate is $0.369 \pm 0.054$,
with a range of 0.303-0.498.

The most variable image, which we label Patient A, had an SD of 0.330 and an
AUPRC range of 0.079--0.935 across seeds. The image at the median SD, Patient
B, had an SD of 0.097 and an AUPRC range of 0.423--0.801. Figure~\ref{fig:patients} (Appendix~\ref{apd:patients}) shows both patients
across five of the 21 seeds; white boxes are radiologist ground truth.

\begin{figure}[htbp]
\floatconts
  {fig:imagesd}
  {\caption{Distribution of per-image AUPRC standard deviation across seeds. Dashed line: median (0.097). Dotted line: 0.02, which 86\% of images exceed.}}
  {\includegraphics[width=\linewidth]{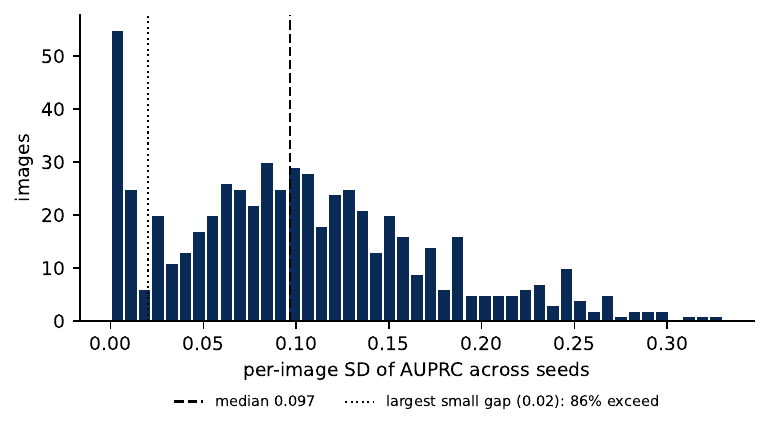}}
\end{figure}

\subsection{Checkpoint Rule Independence} \label{sec:res_checkpoint_independence}
In an exploratory comparison, each seed's best-validation checkpoint was re-scored under the identical protocol. The fixed-epoch checkpoint had lower localization performance: mean AUPRC 0.290 versus 0.328, paired difference 0.038 (95\% CI 0.031-0.046; Wilcoxon $p<0.0001$), with all 21
seeds shifting in the same direction. The best-validation arm had a larger spread: 0.033 versus 0.024 (a difference of 0.009). The paired bootstrap 95\% CI was $[0.0009, 0.0164]$, which excluded zero. A seed's localization rank at its best epoch predicts its rank at epoch 25 (Spearman $\rho=0.70$, $p=0.0004$); per-image difficulty ($\rho=0.91$) and per-image instability ($\rho=0.74$) also persist
across checkpoints. Selected epochs ranged from 3 to 8 with a median of 5.

\subsection{Vanilla Gradient} \label{sec:res_vanilla}
As a pre-registered secondary measurement, vanilla gradient was scored on the
same 21 epoch-25 checkpoints, the same images, and the same scoring
protocol as Grad-CAM (Table~\ref{tab:gc_vs_vg}). The mean AUPRC was 0.369, the per-seed range was
0.354-0.378, the spread was 0.0080, and the bootstrap 95\% CI was $[0.0060,
0.0093]$. The pre-specified reading was that the confidence interval lay
entirely below Grad-CAM's $[0.0144, 0.0309]$. All 21 seeds scored above
Grad-CAM; the lowest vanilla-gradient seed (0.354) exceeded the highest
Grad-CAM seed (0.351). The pointing hit rate was $0.599 \pm 0.024$ for vanilla
gradient against 0.369 for Grad-CAM. The per-image SD median was 0.060
(interquartile range 0.047-0.080) against 0.097 for Grad-CAM. The pre-registration recorded the expectation that vanilla gradient would vary at least as much as Grad-CAM; it varied a third as much.

\citet{arun} rank Grad-CAM (0.41) above vanilla gradient (0.34); on this pipeline, vanilla gradient exceeds Grad-CAM on every seed. The pre-registration labeled any such seed a seed-induced rank reversal. We do not read it that way: because the order holds on all 21 seeds, and each method's spread (0.008 and 0.024) is small relative to the 0.079 gap between the means, it is a level difference between pipelines and not a seed effect (Section~\ref{sec:disc_pipeline}). 
\begin{table}[H]
\centering
\footnotesize
\setlength{\tabcolsep}{3pt}
\renewcommand{\arraystretch}{0.85}

\caption{Grad-CAM vs.\ vanilla gradient across 21 seeds and 601 images.}
\label{tab:gc_vs_vg}
\begin{tabular}{lcc}
\toprule
 & \textbf{Grad-CAM} & \textbf{Vanilla gradient} \\
\midrule
Mean AUPRC             & 0.290 & 0.369 \\
Seed spread (SD)       & 0.0243 & 0.0080 \\
Bootstrap 95\% CI      & $[0.0144,0.0309]$ & $[0.0060,0.0093]$ \\
Pointing-game hit rate & $0.369 \pm 0.054$ & $0.599 \pm 0.024$ \\
Per-image SD, median   & 0.097 & 0.060 \\
Seeds where VG $>$ GC  & \multicolumn{2}{c}{21 of 21} \\
\bottomrule
\end{tabular}

\end{table}

\subsection{Higher-Resolution Grad-CAM} \label{sec:res_layer}
This analysis was added after review and is exploratory. To test whether the coarse $7\times7$ grid produces the spread, we re-extracted Grad-CAM from the output of dense block 3, a $14\times14$ map, on the same 21 epoch-25 checkpoints with no retraining, and scored it under the identical protocol (Table~\ref{tab:layer}\IfFileExists{images/F6_resolution.pdf}{; Figure~\ref{fig:layer}}{}). Re-exporting the $7\times7$ maps with the same script reproduced the original per-seed means to within 0.0001.

\begin{table}[htbp]
\centering
\footnotesize
\setlength{\tabcolsep}{3pt}
\caption{Grad-CAM seed spread by layer. SD/hd.\ is the seed SD divided by the headroom, the mean AUPRC minus the 0.117 chance floor.}
\label{tab:layer}
\resizebox{\linewidth}{!}{%
\begin{tabular}{@{}lcccc@{}}
\toprule
\textbf{Layer} & \textbf{Map} & \textbf{Mean} & \textbf{Seed SD (95\% CI)} & \textbf{SD/hd.} \\
\midrule
Final features & $7\times7$ & 0.290 & 0.0243 $[0.0144, 0.0309]$ & 0.14 \\
Dense block 3 & $14\times14$ & 0.185 & 0.0196 $[0.0115, 0.0243]$ & 0.29 \\
\bottomrule
\end{tabular}}
\end{table}

At $14\times14$ the seed SD is 0.0196, about 20\% below the $7\times7$ value, and the two confidence intervals overlap heavily. Mean AUPRC falls to 0.185, is lower on all 21 seeds, and is below the center prior on every seed, which is consistent with an earlier layer being less class-specific and is why the final layer remains the primary analysis. As a fraction of the headroom above the chance floor, the spread is larger at the finer resolution (0.29 against 0.14). Per image, 73\% of images have a seed SD above 0.02 (86\% at $7\times7$), and the pointing-game hit rate ranges from 0.14 to 0.31 across seeds. The order of seeds is only weakly preserved between layers (Spearman $\rho = 0.30$), so which seed localizes best depends on the layer chosen. The two layers encode different features, so they are not expected to rank seeds alike; the low correlation reflects that rather than instability in the measurement.

Because the layer changes along with the resolution, this result bounds the grid effect and does not isolate it. The coarse grid accounts for at most a modest part of the seed spread.

The upsampling step was tested directly. Re-scoring the same $7\times7$ maps with nearest-neighbor instead of bilinear upsampling, with everything else unchanged, gives a mean AUPRC of 0.2916 against 0.2901 (paired difference $+0.0015$, 95\% CI $-0.0009$ to $0.0036$) and a seed SD of 0.0193 (95\% CI 0.0121--0.0239) against 0.0243. The decrease in spread, $-0.0050$ (paired 95\% CI $-0.0072$ to $-0.0024$), excludes zero, so the interpolation choice accounts for about a fifth of the spread; the remaining four fifths persist under nearest-neighbor upsampling. The order of seeds is almost unchanged (Spearman $\rho = 0.99$), and 87\% of images have a seed SD above 0.02, against 86\% under bilinear upsampling. Re-scoring with bilinear upsampling reproduced the per-seed means in the paper to within 0.0001. This comparison was added after review and is exploratory.

\IfFileExists{images/F6_resolution.pdf}{%
\begin{figure*}[t]
\floatconts
  {fig:layer}
  {\caption{Grad-CAM by layer. Left: per-seed mean AUPRC from the final features ($7\times7$) and from dense block 3 ($14\times14$), seeds sorted by $7\times7$ score, with the center-prior and random baselines. Right: per-seed means at the two layers, with a least-squares fit (Spearman $\rho = 0.30$, $p = 0.19$).}}
  {\includegraphics[width=0.9\linewidth]{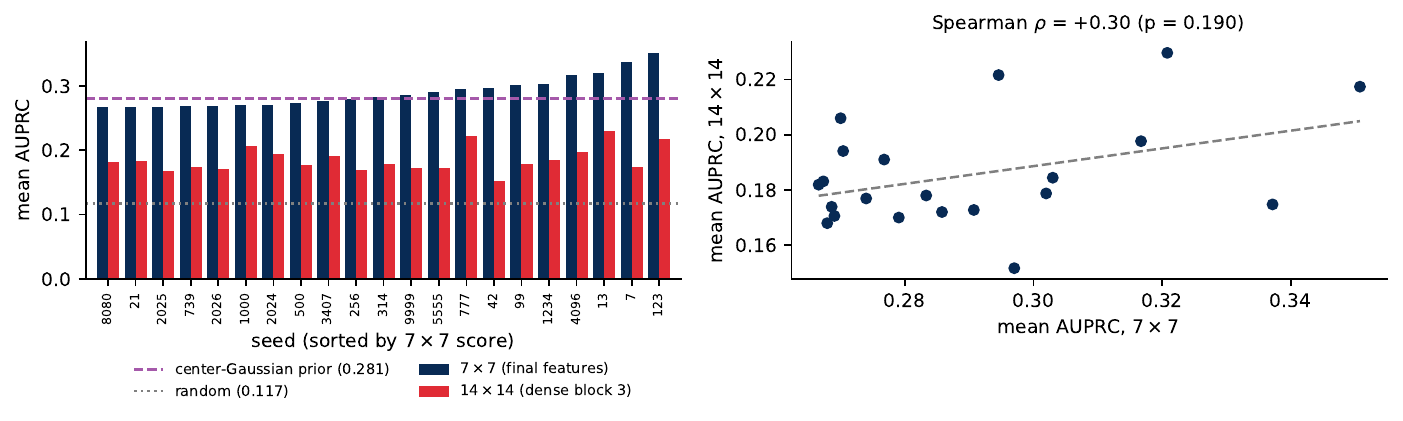}}
\end{figure*}}{}

\subsection{Number of Seeds Needed} \label{sec:res_nseeds}
This analysis was added after review and is exploratory. We subsampled $k$ of the 21 seeds, 200{,}000 draws for each $k$, and recomputed the spread statistic on each draw. With $k = 5$, the central 95\% of estimates runs from 0.007 to 0.037, and 43\% of draws fall within $\pm 25\%$ of the 21-seed value of 0.0243. With $k = 10$, the range is 0.013 to 0.031, and 76\% of draws fall within $\pm 25\%$. Five seeds can understate the spread by a factor of three.\IfFileExists{images/F7_seeds.pdf}{ Figure~\ref{fig:nseeds} shows the full curve.}{}

\IfFileExists{images/F7_seeds.pdf}{%
\begin{figure*}[t]
\floatconts
  {fig:nseeds}
  {\caption{Seeds needed to estimate the spread. Left: median and 95\% interval of the seed SD estimated from $k$ subsampled training runs; the dashed line is the 21-seed value (0.0243). Right: probability that the estimate falls within $\pm25\%$ of the 21-seed value; the dashed line marks the recommended minimum of 10.}}
  {\includegraphics[width=0.9\linewidth]{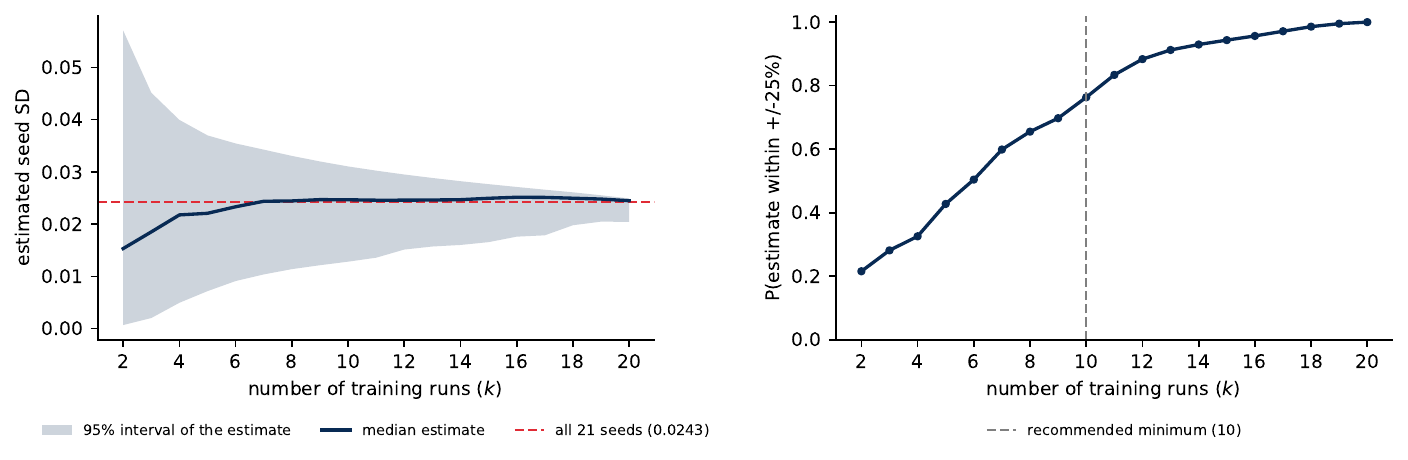}}
\end{figure*}}{}

\section{Discussion}
\subsection{Implications for Saliency Rankings}\label{sec:discussion-baselines}

A Grad-CAM localization score from one training run is one draw from a distribution whose SD, on this pipeline, is 0.024. That is enough for two runs to differ by more than 0.02 in about half of all seed pairs (Section~\ref{sec:res_gaps}) and for the seed to decide whether Grad-CAM beats a center prior (Section~\ref{sec:res_gaussian}). It is not enough to move Grad-CAM past its published neighbors, whose gaps are several SDs wide (Section~\ref{sec:res_flips}), and it does not show that the published ranking is wrong: that ranking comes from a different pipeline, and at most one of its gaps is within a spread we measured.

The variability is method-dependent. Vanilla gradient varied a third as much as Grad-CAM on the same checkpoints (Section~\ref{sec:res_vanilla}), against our registered expectation. A single seed-noise allowance applied to every method would therefore be wrong, and our Grad-CAM estimate should not be carried over to other saliency methods. Vanilla gradient also cleared the center prior on every seed with a much smaller spread, so the closeness of Grad-CAM to that prior is specific to Grad-CAM on this pipeline and not a property of the benchmark.

The spread is not explained by the coarse feature grid or the upsampling step alone: it persists, and is larger relative to headroom, when Grad-CAM is taken from a $14\times14$ layer, and about four fifths of it remain when the maps are upsampled by nearest neighbor instead of bilinearly (Section~\ref{sec:res_layer}).

We recommend three reporting practices for saliency localization scores. First, report the seed SD with a bootstrap confidence interval, estimated from at least 10 seeds (Section~\ref{sec:res_nseeds}). Second, score an image-independent spatial baseline, such as a center prior or an average box, on the same protocol as the saliency maps. Of the three chest-imaging saliency evaluations we surveyed (Appendix~\ref{apd:survey}), only \citet{arun} report one. Third, avoid strict rank claims where the seed intervals of adjacent methods overlap.

\subsection{Pipeline Dependence of the Method Order}\label{sec:disc_pipeline}

\citet{arun} rank Grad-CAM (0.41) above vanilla gradient (0.34). On our pipeline the order is the opposite on all 21 seeds (0.290 against 0.369). This is a level effect and not a seed effect: each method's seed spread (0.024 and 0.008) is small relative to the 0.079 gap between the means, and the order never flips. What the result shows is that a ranking from one setup may not transfer to another.

The two setups differ in backbone (DenseNet-121 against InceptionV3), in the Grad-CAM grid ($7\times7$ against $10\times10$), and in data (all 26{,}684 images against a curated 14{,}863-image subset). Resolution is a confound we cannot remove: our Grad-CAM map is upsampled from 49 cells, while vanilla gradient is computed at the pixel level of the $224\times224$ input. The dense block 3 analysis does not settle this, because mean AUPRC fell at the finer layer, and it says nothing about how the level would change on an InceptionV3 grid. We therefore do not claim that either order is the correct one, and published comparator values should not be read against ours in absolute level.

\subsection{Aggregate Versus Case-Level Stability}

Instability is larger at an individual level than the aggregate (Section ~\ref{sec:res_image/patient}). Our results, therefore, indicate that the map presented for a given patient depends substantially on which seed the model was trained on. Thus, a patient-level map should be interpreted as reflecting the particular model run from which it was obtained, rather than as a stable property of the system.

\subsection{Checkpoint Choice}

\citet{arun} trained with early stopping on initial model selection on validation ROC-AUC, so their evaluated checkpoint corresponds more closely to our best-validation arm rather than the fixed 25 epochs specified in our pre-registration. The best-validation arm was pre-registered as exploratory because the selected epoch varies by seed (Section \ref{sec:res_checkpoint_independence}), which confounds seed variability with checkpoint-selection variability.

The best-validation arm was shown to localize better, and it was also more seed-variable, with the paired difference in spread excluding zero (Section \ref{sec:res_checkpoint_independence}). For Grad-CAM, selecting on validation performance therefore raises the localization level while increasing the spread across seeds, so it is not available as a mechanism for reducing seed-induced variability. At either checkpoint the Grad-CAM spread is at least 0.024, so the spread reported in Section~\ref{sec:res_gaps} is not an artifact of the fixed-epoch rule.

Vanilla gradient, scored on the same 21 best-validation checkpoints (Appendix~\ref{apd:bestarm}), also localizes better there (mean 0.420 against 0.369), but its spread does not change (0.0083 against 0.0080). It scores above Grad-CAM on all 21 seeds at both checkpoints, and its spread is about a quarter of Grad-CAM's on the best-validation arm. The method order and the difference in spread between the methods therefore do not depend on the checkpoint rule, and neither method reaches the average-box baseline (0.450) on any seed at either checkpoint.

\subsection{Relation to Prior Repeatability Testing}

\citet{arun} assessed the repeatability of saliency maps by training two separately initialized models and then comparing the resulting maps by structural similarity, reporting $0.68 \pm 0.16$ for Grad-CAM and classifying it as repeatable. Two observations cannot characterize variability, and our results highlight that map similarity is distinct from score stability: maps may be visually similar while the scores derived from them differ substantially. Despite moderate cross-seed map agreement (Spearman correlation of $0.63 \pm 0.25$), localization AUPRC varied from 0.267 to 0.351, suggesting that map-level repeatability alone may not establish ranking stability.

\subsection{Pre-Registration}

The study was pre-registered before confirmatory training; amendments and the corrected H2 analysis are documented in Appendix \ref{apd:prereg}, labeled ``post-hoc.'' Pre-registration constrains analysis timing but does not prevent specification errors.

\subsection{Limitations}

We measure one saliency method, Grad-CAM, together with vanilla gradient as a pre-registered secondary measurement. Their spreads differ by roughly a factor of three (Section~\ref{sec:res_vanilla}), so seed spread is method-dependent, and our estimate should not be extrapolated to the other six methods in either direction.

Published comparator values \cite{arun} come from a different InceptionV3 pipeline and are therefore not directly comparable in absolute level.

This study evaluates a single dataset, model architecture, training configuration, and task (pneumonia detection on frontal radiographs), so broader generalization remains untested. We do not claim that the specific magnitude of seed spread measured here will generalize—only the broader recommendation to measure and report it. The confirmatory analysis uses the final epoch (epoch 25); best-validation arm analysis is exploratory. Twenty-one seeds provide a finite spread estimate; additional seeds would narrow its uncertainty. Future work should extend this evaluation to lesion-type classification, other imaging modalities, and different anatomical regions. Each extension probes a factor held fixed in our study: the spatial concentration of the target finding, whether the effect is unique to chest radiography, and whether a content-free baseline remains competitive.
 
The reference standard is challenge bounding boxes, not clinical segmentations, scored on the 601 box-bearing images only, so behavior on pneumonia-free images is not measured.

We do not claim that InceptionV3 at higher resolution would show a spread of 0.024. The dense block 3 analysis (Section~\ref{sec:res_layer}) bounds the effect of the grid on our own backbone, but it changes the layer as well as the resolution.

Determinism was verified within a single software and hardware environment. Reproducibility across environments was not tested.

We measure the magnitude of the seed-induced variance rather than its sources. \citet{arun} attribute part of the variability in their own maps to up-sampling from a coarse feature grid, and ours is coarser still, with 49 spatial units against their 100. Replacing bilinear with nearest-neighbor upsampling reduces our spread by about a fifth (Section~\ref{sec:res_layer}), which bounds the contribution of the interpolation step but not of the grid itself. Our vanilla-gradient comparison cannot isolate the grid's contribution, since the two methods also differ in the layer used, in sign handling, and in the method itself.

\section{Conclusion}

This study evaluated seed stability of Grad-CAM localization across 21 seeds under a fixed training and evaluation pipeline. Classification performance was highly stable (ROC-AUC 0.858 ± 0.003), whereas localization varied substantially, with AUPRC ranging from 0.267 to 0.351 (SD = 0.024). Within this pipeline, about half of all seed pairs differed in mean AUPRC by more than 0.02, and the seed alone decided whether Grad-CAM scored above or below an image-independent center prior; neither Grad-CAM nor vanilla gradient beat an average-box baseline on any seed. The spread is method-dependent: vanilla gradient varied a third as much ($0.008$). Vanilla gradient also scored above Grad-CAM on every seed, the opposite of the published order, which is a difference between pipelines and not a seed effect. Against the published ranking, at most one adjacent gap is within a spread we measured, so these results do not show that ranking to be unstable. We recommend reporting the seed SD with a bootstrap confidence interval over at least 10 seeds, together with an image-independent baseline on the same scorer, for any saliency localization score.

\acks{Generative AI tools were used to draft and revise portions of the text and for parts of the analysis and figure code. The authors designed and ran the experiments, wrote or reviewed all text, verified all reported numbers, and take responsibility for the content.

We thank the anonymous ML4H reviewers and area chair, whose feedback substantially improved this paper. We thank the Radiological Society of North America and its collaborators for making the RSNA Pneumonia Detection Challenge dataset publicly available. Experiments were run on Google Colab. This work received no external funding.}
\ifmlhdemo\else

\bibliography{ref}

\clearpage

\appendix
 
\section{Comparator Table}\label{apd:comparator}
 
Per-method pneumonia detection AUPRC from \citet{arun} (Table~3, RSNA
pneumonia detection, InceptionV3-generated maps), with the seven adjacent
gaps used as the reference ranking throughout this paper.
 
\begin{table}[htbp]
\centering
\small
\caption{Published per-method AUPRC and adjacent gaps.}
\label{tab:comparator}
\begin{tabular}{@{}rlcc@{}}
\toprule
\textbf{Rank} & \textbf{Method} & \textbf{AUPRC} & \textbf{Gap} \\
\midrule
1 & XRAI  & $0.52 \pm 0.22$ & 0.11 \\
2 & GCAM  & $0.41 \pm 0.23$ & 0.07 \\
3 & GRAD  & $0.34 \pm 0.16$ & 0.02 \\
4 & IG    & $0.32 \pm 0.16$ & 0.00 \\
4 & GGCAM & $0.32 \pm 0.17$ & 0.15 \\
6 & SG    & $0.17 \pm 0.13$ & 0.00 \\
6 & GBP   & $0.17 \pm 0.11$ & 0.01 \\
8 & SIG   & $0.16 \pm 0.13$ & --- \\
\midrule
  & AVG baseline & $0.47 \pm 0.27$ & \\
  & RetinaNet    & $0.60 \pm 0.26$ & \\
\bottomrule
\end{tabular}
\end{table}
 
Two of the gaps are ties at the reported precision and carry no evidence
about seed spread. Of the gaps adjacent to a method whose spread we measured
(0.11, 0.07, and 0.02), only the 0.02 gap is within the Grad-CAM seed spread
of 0.0243, and it exceeds the vanilla-gradient spread of 0.0080
(Section~\ref{sec:res_gaps}). RetinaNet is reported as 0.596 in \citet{arun}; the pre-registration (Appendix~\ref{apd:prereg}) rounded it to 0.59.
\section{Unamended Sensitivity Run}\label{apd:sensitivity}
 
Before the rectification amendment of 2026-09-01 (Appendix~\ref{apd:prereg}),
the confirmatory arm was scored once under the original protocol without
map rectification. That run gave a mean AUPRC of 0.2853 and a spread of
0.0242 (bootstrap 95\% CI $[0.0146, 0.0307]$), against 0.2901 and 0.0243
($[0.0144, 0.0309]$) under the amended protocol. The spread statistic
changed by less than 0.0001.

\section{H2 Post-Hoc Analysis}\label{apd:h2posthoc}
This analysis is post-hoc rather than pre-registered, and corrects the H2
substitution test reported in Section~\ref{sec:res_flips}. The registered
procedure substituted each seed's raw mean Grad-CAM score (0.290) directly
into \citet{arun}'s published table, where Grad-CAM is listed at 0.41; because
0.290 sits below the next-ranked method GRAD (0.34), 20 of 21 seeds dropped
one position purely from the level offset between the two pipelines rather
than from seed variation. The corrected version instead substitutes each
seed's deviation from the 21-seed mean, added back to the published value
(substituted score $= 0.41 + (\text{seed score} - 0.290)$), which preserves
seed-to-seed variation while removing the level offset. Under this centering,
no seed produces an adjacent flip: Grad-CAM's published neighbors sit 0.07
below and 0.11 above, and the largest per-seed deviation from the mean is
about 0.061 (range 0.267-0.351 around 0.290), well inside both margins. The
single flip observed under the registered test is therefore a level artifact
rather than evidence of seed-induced rank instability, consistent with the
reading given in Section~\ref{sec:res_flips}. The vanilla-gradient measurement
(\S\ref{sec:res_vanilla}) was registered as the direct test of cross-method rank
reversal. The order of the two methods did not change on any seed, so it shows
a difference between pipelines and not a seed-induced reversal.

\begin{figure*}[!t]
\floatconts
  {fig:patients}
  {\caption{Grad-CAM maps across five seeds. Top: Patient A, highest variability
  (SD 0.330; AUPRC 0.079--0.935). Bottom: Patient B, median variability
  (SD 0.097; AUPRC 0.423--0.801). White boxes show ground truth.}}
  {\includegraphics[width=\textwidth]{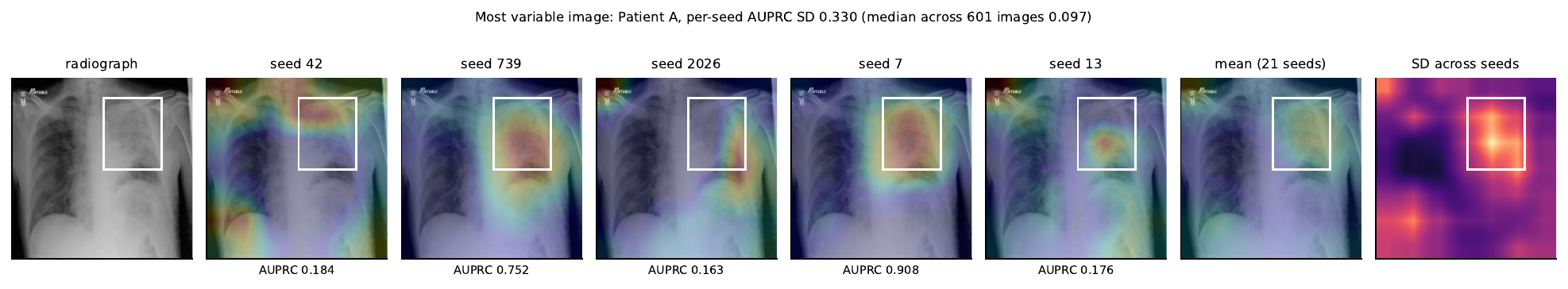}\\[1.5ex]
   \includegraphics[width=\textwidth]{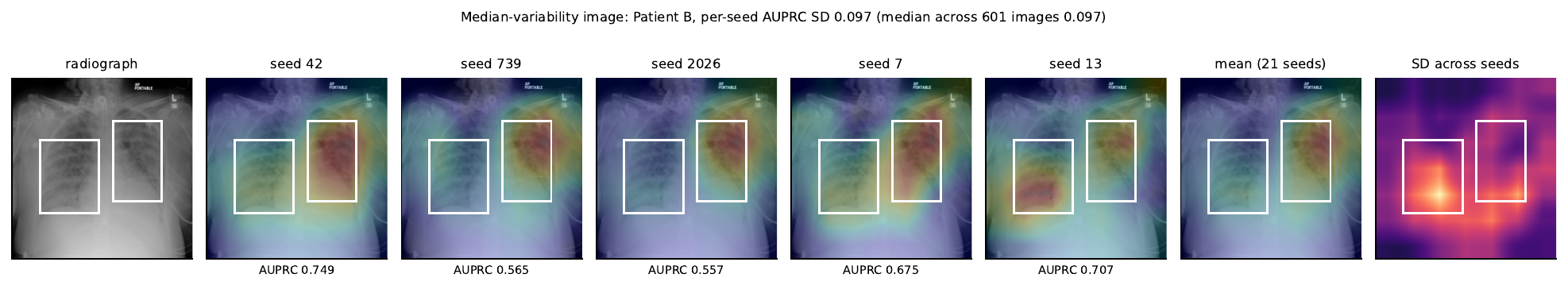}}
\end{figure*}

\section{Best-Validation Checkpoints}\label{apd:bestarm}
This analysis was added after review and is exploratory. Each seed's checkpoint with the highest validation ROC-AUC (epochs 3--8) was scored with both methods under the protocol of Section~\ref{sec:scoring}. The best-validation vanilla-gradient maps were regenerated on an A100; regenerated epoch-25 maps agree with the paper's exported maps to a mean per-image AUPRC difference of 0.0008, and re-scoring the exported epoch-25 maps reproduces the values in Table~\ref{tab:gc_vs_vg}.

\begin{table}[htbp]
\centering
\footnotesize
\setlength{\tabcolsep}{3pt}
\caption{Grad-CAM and vanilla gradient on the epoch-25 and best-validation checkpoints (21 seeds, 601 images). Differences are paired by seed, with 95\% bootstrap CIs; Grad-CAM values repeat Section~\ref{sec:res_checkpoint_independence}.}
\label{tab:bestarm}
\resizebox{\linewidth}{!}{%
\begin{tabular}{@{}lcccc@{}}
\toprule
 & \multicolumn{2}{c}{\textbf{Grad-CAM}} & \multicolumn{2}{c}{\textbf{Vanilla gradient}} \\
 & \textbf{Epoch 25} & \textbf{Best} & \textbf{Epoch 25} & \textbf{Best} \\
\midrule
Mean AUPRC & 0.290 & 0.328 & 0.369 & 0.420 \\
Seed SD & 0.0243 & 0.0332 & 0.0080 & 0.0083 \\
Seed SD 95\% CI & $[0.0144, 0.0309]$ & $[0.0196, 0.0425]$ & $[0.0060, 0.0093]$ & $[0.0054, 0.0106]$ \\
Per-seed range & 0.267--0.351 & 0.274--0.403 & 0.354--0.378 & 0.407--0.440 \\
\midrule
Best minus epoch 25, mean & \multicolumn{2}{c}{$+0.038$ $[0.031, 0.046]$} & \multicolumn{2}{c}{$+0.050$ $[0.046, 0.055]$} \\
Best minus epoch 25, SD & \multicolumn{2}{c}{$+0.009$ $[0.0009, 0.0164]$} & \multicolumn{2}{c}{$+0.0003$ $[-0.0031, 0.0038]$} \\
Seed rank, Spearman $\rho$ & \multicolumn{2}{c}{0.70} & \multicolumn{2}{c}{0.18} \\
\bottomrule
\end{tabular}}
\end{table}

Vanilla gradient scores above Grad-CAM on all 21 seeds on both arms, by a mean of 0.079 (95\% CI 0.069--0.088) at epoch 25 and 0.091 (0.079--0.103) on the best-validation arm. The seed order of vanilla gradient is not preserved between checkpoints ($\rho = 0.18$, $p = 0.42$), unlike Grad-CAM's ($\rho = 0.70$); with a spread of 0.008, small differences between seeds are expected to reorder, so we do not interpret this.

\section{Per-Patient Examples}\label{apd:patients}
Figure~\ref{fig:patients} shows Grad-CAM maps from five of the 21 seeds for the most variable test image (Patient A) and for the image at the median per-image SD (Patient B).

\section{Surveyed Benchmarks}\label{apd:survey}
Table~\ref{tab:survey} records, for the chest-imaging saliency evaluations discussed in Section~2, whether each reports an image-independent spatial baseline and whether it reports variance of a localization score across training runs. Statements in this paper about how often such baselines are reported refer to this set only.

\begin{table*}[t]
\centering
\small
\caption{Chest X-ray saliency benchmarks surveyed for Section~\ref{sec:discussion-baselines}. ``Content-free baseline'' means a localization map that does not depend on the input image. ``Training-run variance'' means the localization score is reported across separately trained models.}
\label{tab:survey}
\begin{tabular}{@{}>{\raggedright\arraybackslash}p{2.6cm}>{\raggedright\arraybackslash}p{2.6cm}>{\raggedright\arraybackslash}p{2.8cm}>{\raggedright\arraybackslash}p{3.6cm}>{\raggedright\arraybackslash}p{3.2cm}@{}}
\toprule
Benchmark & Data & Localization metric & Content-free baseline & Training-run variance \\
\midrule
\citet{arun} & RSNA Pneumonia, SIIM-ACR Pneumothorax & Pixel AUPRC; SSIM between maps & Yes: average mask of training and validation boxes (RSNA AUPRC 0.465) & No: two replicate models, compared by map similarity (SSIM) \\
\citet{saporta2022} & CheXlocalize (CheXpert) & mIoU, hit rate & No: compared with a human benchmark only & No: checkpoint ensemble; bootstrap over test images \\
\citet{zhang2024} & CheXpert, brain MRI & Prediction-saliency correlation & No: maps not scored against annotations & No \\
This work & RSNA Pneumonia & Pixel AUPRC & Yes: center prior and average box & Yes: 21 seeds \\
\bottomrule
\end{tabular}
\end{table*}

\section{Reproducibility Details}\label{apd:repro}
\textbf{Determinism settings.} Deterministic algorithms were enabled throughout \citep{paszke2019}, identical library versions were used across all runs, and images were drawn from a pre-built \texttt{.npy} cache and resized identically. All training was executed on a single Colab account using an NVIDIA A100 GPU. Determinism was verified in this one software and hardware environment only.

\textbf{Rehearsal.} Before any confirmatory run, seed 42 was trained twice at epochs = 5, T\_max = 5, rather than the full frozen configuration. The resulting weights were byte-identical.

\textbf{Checkpoint loading.} Checkpoints were loaded with \texttt{strict=True}.

\textbf{Vanilla-gradient export.} Seed 42 was exported twice and both outputs were hashed. The SHA-256 hashes matched,
\texttt{\seqsplit{c9ffc0eed01a47614314d56491274036e76445e9fecb7003ead7f8e592ce1bb7}}, and
the seed-42 output from the full run reproduced the rehearsal hash exactly.

\textbf{Image identifiers.} Patient A and Patient B in Section~\ref{sec:res_image/patient} are the RSNA patients whose identifiers begin a3215a02 and cf1fc4a2.

\section{Pre-Registration}\label{apd:prereg}

\subsection*{Pre-Registered Analysis Plan}
 
\textbf{Seed Stability of Grad-CAM Localization Rankings in Chest X-ray
Pneumonia Detection}
 
\textbf{Date written:} August 31, 2026.
 
\textbf{Status:} This document was written and timestamped in the shared
project Drive prior to the completion of any of the 21 experimental training
runs. All confirmatory analyses reported in the paper follow this plan.
Analyses not specified here are labeled exploratory in the paper.
 
\textbf{Version 2 (Aug 31, 2026).} Supersedes v1. Change: frozen configuration
re-specified after a pipeline-native hyperparameter search (torchxrayvision
mimic\_nb initialization; 25-trial Optuna on the confirmatory pipeline).
Hypotheses, reference values, metrics, and analysis plan unchanged from v1.
 
\textbf{Version 3 (Sept 1--2, 2026).} All v2 text retained; amended passages
are marked below with the superseded v2 wording followed by the dated
replacement. Each amendment is listed in the log with its reason and its timing
relative to the results it could affect.
 
\subsubsection*{Amendments log}
 
\begin{itemize}
\item \textbf{2026-09-01 · \S5 · Map rectification added.} The scorer rectifies
the raw $7\times7$ Grad-CAM map (ReLU) before max-normalization, per Grad-CAM
Eq.~2 \citep{selvaraju2017} and consistent with \citet{arun}. Reason: v2
specified max-normalization ``to [0,1],'' which presupposes a non-negative map,
but omitted the rectification step. Timing: amendment drafted $\sim$4:40 PM CDT
from the run notebook, before any epoch-25 score had been seen by the authors;
an epoch-25 scoring run under the original text completed $\sim$5:10 PM, before
the amendment posted; the confirmatory arm was re-scored under the amended
protocol and the unamended output is retained as a sensitivity result
(Appendix~\ref{apd:sensitivity}).
 
\item \textbf{2026-09-01 · \S4, \S5 · Checkpoint $[N] = 25$.} Reason: the
training code retained only the best-validation and final-epoch checkpoints per
seed; intermediate epochs were not saved, so the fixed-epoch analysis uses the
final epoch of the pre-specified 25-epoch cosine schedule. Per-seed validation
AUC at epoch 25 was $0.846 \pm 0.002$, roughly 0.02 below each seed's peak
(epochs 3 to 8, median 5). The best-checkpoint arm remains exploratory (\S7)
because the selected epoch varies by seed.
 
\item \textbf{2026-09-01 · \S3.2, \S3.3 · Comparator table corrected.} Guided
backpropagation (GBP, $0.17 \pm 0.11$) is stated in \citet{arun} Table~3 (RSNA
pneumonia); the v2 note claiming it was unstated was incorrect, and GBP was also
omitted from the analysis code's hard-coded copy of the table. Restored: eight
methods, seven adjacent gaps (0.11, 0.07, 0.02, 0.00, 0.15, 0.00, 0.01). No
per-image scores affected. C1's gap count changes from 3 of 6 to 4 of 7.
Published values are for InceptionV3; DenseNet-121 detection values were not
retrievable from the published figure, so per \S3.5 the InceptionV3 gaps serve
as the reference and absolute levels are not compared, only spread against gaps.
 
\item \textbf{2026-09-01 · H2 · Analysis note, registered text unchanged.} The
two-flip threshold is unreachable under single-method substitution: a
substituted score can displace at most one adjacent neighbor. H2 is reported
as registered. A post-hoc analysis centring each seed's deviation on the
published Grad-CAM value is reported in Appendix~\ref{apd:h2posthoc} and
labeled post-hoc.
 
\item \textbf{2026-09-02 · \S5, \S7 · M1 added.} Pre-registered secondary
measurement of vanilla-gradient seed spread on the same 21 epoch-25
checkpoints, entered before any GRAD map was computed. See \S5, M1. \S7
amended to carve out M1 from the ``additional saliency methods'' exclusion.
\end{itemize}
 
\subsubsection*{1. Purpose}
 
We measure whether saliency-method localization performance, as ranked by
published single-training-run evaluations \citep{arun}, is stable under
retraining with different random seeds. We retrain one fixed pipeline 21 times,
changing only the random seed, generate Grad-CAM maps from each resulting
model, score them against radiologist ground truth using \citet{arun}'s
protocol, and compare the seed-induced variability to the published between-method
score gaps.
 
An exploratory 5-seed pilot, conducted prior to this document on a different
hyperparameter configuration, used the same initialization family
(torchxrayvision mimic\_nb) later adopted here. That adoption was made before
any confirmatory run, for pipeline maturity and compute feasibility, and
hyperparameters were re-searched from scratch on the confirmatory pipeline. No
pilot result feeds any confirmatory analysis.
 
\subsubsection*{2. Hypotheses (confirmatory)}
 
\textbf{H1 (Claim C1 --- variability vs.\ gaps):} The distribution of Grad-CAM
localization utility scores across the 21 measurement seeds will have a spread
(defined in \S6.2) comparable to or exceeding the published score gaps between
adjacently-ranked saliency methods in \citet{arun}'s pneumonia results.
Falsifiable form: if seed-induced spread is small relative to every adjacent
gap, H1 is unsupported and we report that.
 
\textbf{H2 (Claim C2 --- ranking flips):} Seed-induced score variation is large
enough that, if each seed's Grad-CAM score were substituted into
\citet{arun}'s published ranking, the adjacent-pair ordering would flip for at
least 2 of 7 adjacent pairs in at least 3 of 21 seeds. Falsifiable form: fewer
flips = H2 unsupported; we report the observed flip count either way.
 
\subsubsection*{3. Fixed reference values (from \citet{arun})}
 
\textbf{3.1 Scoring protocol used:} Area under the precision-recall curve
(AUPRC), computed per image, threshold-free. Pixels inside the ground-truth
bounding boxes are treated as positive labels and pixels outside as negative;
each pixel of the (upsampled, normalized) saliency map is treated as a
continuous output from a binary classifier, and AUPRC is computed over the
resulting precision-recall curve. No binarization or thresholding of the map
occurs anywhere in the protocol. Detection utility is scored on the box-bearing
(positive) test images.
 
\textbf{3.2 Per-method pneumonia detection scores} (\citet{arun}, Table/Fig~2B;
InceptionV3-generated maps, mean $\pm$ SD AUPRC). Amended 2026-09-01: GBP row
added; ranks 6--8 renumbered. See Table~\ref{tab:comparator}
(Appendix~\ref{apd:comparator}) for the full table. Baselines: AVG mask
$0.47 \pm 0.27$; RetinaNet $0.59 \pm 0.26$.
 
v2 note: ``GBP's detection AUPRC is not stated in their text; it appears only in
their Fig~2B/supplement. C2 is computed over the 7 methods with stated values;
if the GBP value is retrieved from the figure before analysis, it is added and
noted.'' Amended 2026-09-01: GBP $0.17 \pm 0.11$ is stated in \citet{arun}
Table~3 (verified against the paper). Eight methods are used throughout.
 
\textbf{3.3 Adjacent gaps (computed from 3.2):} gap(XRAI$\to$GCAM) = 0.11 ·
gap(GCAM$\to$GRAD) = 0.07 · gap(GRAD$\to$IG) = 0.02 · gap(IG$\to$GGCAM) = 0.00
· gap(GGCAM$\to$SG) = 0.15 · gap(SG$\to$GBP) = 0.00 · gap(GBP$\to$SIG) = 0.01.
v2: ``Three of the six adjacent gaps are $\le$0.02.'' v3: Four of the seven
adjacent gaps are $\le$0.02; two of those are exact ties at reported precision.
 
\textbf{3.4 Their repeatability testing:} \citet{arun} assessed repeatability
by training two separately initialized models of the same architecture and
comparing the resulting saliency maps via SSIM ($n=2$). Grad-CAM passed their
repeatability criterion on the pneumonia dataset. Whether localization utility
scores—and the method rankings built on them—survive retraining was not
tested and $n=2$ cannot characterize the variance of any score. That untested
quantity is precisely what this study measures.
 
\textbf{3.5 Architecture comparability caveat:} the reference scores above are
from InceptionV3-generated maps (their stated values); our pipeline retrains
DenseNet-121, an architecture they also evaluated. If DenseNet-specific
detection AUPRC values are retrievable from their Fig~2B/supplement before
analysis, those are used as the primary ruler with InceptionV3 as secondary;
otherwise the InceptionV3 gaps serve as the reference with this caveat stated in
the paper. (Outcome, 2026-09-01: not retrievable; InceptionV3 gaps are the
reference.)
 
\subsubsection*{4. Experimental pipeline (frozen)}
 
\textbf{Model/config:} DenseNet-121 initialized from torchxrayvision
densenet121-res224-mimic\_nb, trained end-to-end (no frozen layers).
Hyperparameters: lr $4.448862857672661\times10^{-4}$, weight decay
$1.3560236266648827\times10^{-5}$, dropout 0.3366734543720239, batch size 128,
AdamW, cosine annealing ($T_{\max}=25$). v2: ``$[N]$ epochs fixed for every
seed.'' v3: 25 epochs fixed for every seed (see Amendments log, 2026-09-01).
Loss: 2-class cross-entropy with inverse-frequency class weights. Only the seed
differs between runs.
 
\textbf{Seeds:} [42, 739, 2026, 7, 13, 21, 99, 123, 256, 314, 500, 777, 1000,
1234, 2024, 2025, 3407, 4096, 5555, 8080, 9999]
 
\textbf{Hardware:} All 21 training runs and all Grad-CAM generation execute on a
single Colab account (one author, NVIDIA A100 class), which must pass the bit-identical
same-seed rehearsal (frozen configurations, seed 42, 5 epochs, run twice, byte-identical
final weights) before any confirmatory run launches. No run or map generation
occurs on any other account or machine. The hyperparameter search ran on the
same account.
 
\textbf{Data:} RSNA Pneumonia Detection Challenge dataset, frozen train/val/test
splits (files: train\_split.csv / val\_split.csv / test\_split.csv). Test set:
601 images with radiologist bounding boxes as ground truth.
 
\textbf{Determinism:} deterministic algorithms enabled; identical library
versions across all runs; images served from the pre-built .npy cache and
resized identically to $224\times224$ in every run.
 
\textbf{Hyperparameters:} selected by a 25-trial Optuna search on this exact
pipeline (DenseNet-121, mimic\_nb initialization, search seed 42) completed
before any confirmatory run; best trial validation ROC-AUC 0.8684. The optimum
was flat: all completed trials fell within $\pm0.02$ ROC-AUC.
 
\textbf{Seed inclusion:} All 21 seeds are analyzed. No seed is excluded for any
reason, including anomalous scores; anomalies are the object of study.
 
\subsubsection*{5. Map generation and scoring (pinned choices)}
 
\textbf{Grad-CAM:} computed on each run's final trained model (v2: ``epoch
$[N]$''; v3: epoch 25 final checkpoint, see Amendments log 2026-09-01), from the
post-ReLU final DenseNet feature block, backpropagating the single pneumonia
logit. Raw $7\times7$ float maps saved per (seed, image).
 
\textbf{Rectification (amended 2026-09-01):} the raw $7\times7$ map is rectified
(ReLU; negative values set to zero) at scoring time, before max-normalization,
per Grad-CAM Eq.~2 \citep{selvaraju2017} and consistent with \citet{arun}.
Rectification is part of the map's definition, not a scoring threshold; the
rectified continuous map is scored directly. The exploratory best-checkpoint arm
is re-scored under the amended protocol so the paired comparison (\S7) uses one
scorer.
 
\textbf{Normalization:} per-image max-normalization of the rectified map to
[0,1] (max clamped at $10^{-8}$ minimum).
 
\textbf{Upsampling:} bilinear, $7\times7 \to 1024\times1024$, applied at scoring
time.
 
\textbf{Threshold:} none. The protocol is threshold-free (per \S3.1): the
continuous normalized map is scored directly.
 
\textbf{Primary score:} per-image AUPRC of the continuous normalized upsampled
map against the binary box mask (pixels in any ground-truth box = positive), per
\citet{arun}. Implemented as sklearn
\texttt{average\_precision\_score(mask.flatten(), map.flatten())}.
 
\textbf{Secondary score (pre-registered):} hit rate (pointing game): the
fraction of images whose maximum-intensity map location falls inside any
ground-truth box.
 
\textbf{Negative (no-pneumonia) test images:} excluded from localization
scoring; scoring is performed on the 601 box-bearing test images, consistent
with \citet{arun}.
 
\textbf{Checkpoint $[N] = 25$ (amended 2026-09-01):} the final epoch of the
pre-specified 25-epoch cosine schedule. The training code retained only the
best-validation and final-epoch checkpoints per seed; intermediate epochs were
not saved, so the fixed-epoch analysis uses the final epoch. Per-seed validation
AUC at epoch 25 was $0.846 \pm 0.002$, roughly 0.02 below each seed's peak
(epochs 3--8, median 5). The best-checkpoint arm is exploratory (\S7) because
the selected epoch varies by seed.
 
\textbf{M1 (pre-registered secondary measurement, added in v3.1, 2026-09-02,
before any GRAD map was computed):} Vanilla gradient saliency (absolute input
gradient of the pneumonia logit, $1\times224\times224$, no smoothing) on the
same 21 epoch-25 checkpoints and 601 images, scored under the identical \S5
protocol. We report GRAD's seed spread (SD of per-seed mean AUPRC) with 95\%
bootstrap CI, and the number of seeds in which GRAD $\ge$ Grad-CAM.
\begin{itemize}
\item \textit{Pre-specified interpretation.} CI overlapping Grad-CAM's
[0.0144, 0.0309]: the cross-method transfer assumed in C1 is empirically
supported for this pair. CI entirely above: seed variability is at least as large
for a second method and C1's conclusion extends. CI entirely below: seed
variability is method-specific and C1 is restricted to gaps involving methods of
measured spread. Any seed with GRAD $\ge$ Grad-CAM is a directly observed
seed-induced rank reversal between adjacent published methods.
\item \textit{Expectation, stated for the record:} GRAD spread $\ge$ Grad-CAM
spread, on the basis of lower GRAD cross-model repeatability in \citet{arun}
(SSIM 0.30 vs 0.68, Table~4).
\item \textit{Motivation:} replaces the mis-specified H2 substitution test with
a direct measurement on outcomes unobserved at registration.
\item \textit{Determinism check:} one seed's GRAD maps computed twice and hashed
before the full run.
\end{itemize}
 
\subsubsection*{6. Confirmatory analyses (exact statistics)}
 
\textbf{6.1 Per-image variability:} for each of the 601 test images, the standard
deviation of its AUPRC across the 21 seeds, summarized by median and IQR across
images.
 
\textbf{6.2 C1 test:} the seed-induced spread statistic = the standard deviation
of per-seed mean AUPRC across the 21 seeds. Compared against each adjacent gap
from \S3.3. Reported with a bootstrap 95\% CI (1,000 resamples over seeds).
 
\textbf{6.3 C2 test:} for each seed, substitute that seed's mean Grad-CAM score
into the published ranking; count adjacent-pair inversions. Report the flip
matrix (seed $\times$ pair), total flip rate, and bootstrap CI. H2 criterion:
$\ge$2/7 pairs flipped in $\ge$3/21 seeds.
 
\textbf{6.4 Model-equivalence control:} test AUC of all 21 models, reported as
mean $\pm$ SD, establishing that classification performance is stable while (or
whether) maps move.
 
\textbf{6.5 Exclusion rules:} all-zero maps scored as zero-overlap and
counted/reported. A crashed run is re-executed once with the same seed; if it
fails again, the failure is documented and the seed excluded (reported).
 
Everything else (per-image instability correlates, stable/unstable exemplars,
qualitative figures) is exploratory and labeled as such.
 
\subsubsection*{7. What this plan does NOT include}
 
External validation on other datasets; additional saliency methods beyond the
pre-registered M1 (vanilla gradient; see \S5), including integrated gradients,
occlusion, and XRAI (v2 listed these without the M1 carve-out; amended
2026-09-02); alternative preprocessing pipelines; intermediate-epoch checkpoint
analysis; and augmentation-axis comparisons are explicitly out of scope for this
study and are designated follow-up work.
 
\medskip
\noindent Signed by all three student authors, 08/31/26. Written prior to
completion of any experimental run. Amendments of 2026-09-01 and 2026-09-02
entered by one author; the other two notified in the team channel 1:20 AM
09/02/26.

\fi
\end{document}